\documentclass[11pt,a4paper]{article}
\usepackage{fontspec}
\newfontfamily\hindifont{NotoSerifDevanagari-Regular.ttf}[Script=Devanagari,Scale=0.9,BoldFont=NotoSerifDevanagari-Bold.ttf]
\newcommand{\hindi}[1]{{\hindifont #1}}
\usepackage[a4paper,top=2.2cm,bottom=2.4cm,left=2.3cm,right=2.3cm]{geometry}
\usepackage{microtype}
\usepackage{amsmath,amssymb}
\usepackage{graphicx}
\usepackage{booktabs,array}
\usepackage{enumitem}
\usepackage[skins]{tcolorbox}
\usepackage{xcolor}
\usepackage[font=small,labelfont=bf,skip=6pt]{caption}
\usepackage{titlesec}
\usepackage{xurl}
\usepackage[colorlinks=true,linkcolor=black,citecolor=black,urlcolor=black]{hyperref}
\hypersetup{pdftitle={Manushya-7B: Full-Duplex Spoken Dialogue in Hindi},
  pdfauthor={Indrayudh Mandal, Vandan Raval, Mayank Singh}}

\definecolor{boxgray}{RGB}{245,245,246}
\definecolor{metagray}{RGB}{105,105,105}
\titleformat{\section}{\normalfont\large\bfseries}{\thesection}{0.8em}{}
\titleformat{\subsection}{\normalfont\normalsize\bfseries}{\thesubsection}{0.8em}{}
\titlespacing*{\section}{0pt}{14pt}{6pt}
\titlespacing*{\subsection}{0pt}{10pt}{4pt}
\begin{document}

\thispagestyle{plain}
\begingroup
\setlength{\parskip}{0pt}\setlength{\parindent}{0pt}
{\fontsize{18}{22}\selectfont\bfseries Manushya-7B: Full-Duplex Spoken Dialogue in Hindi\par}
\vspace{7pt}
{\large A 7.7B Speech-to-Speech Model Trained on 16,503 Hours of Web Conversation\par}
\vspace{16pt}
{\large Indrayudh Mandal,\enspace Vandan Raval,\enspace Mayank Singh\par}
\vspace{7pt}
{\color{metagray} Lingo Research Group, IIT Gandhinagar\par}
\endgroup
\vspace{14pt}

\begin{tcolorbox}[enhanced,colback=boxgray,colframe=boxgray,boxrule=0pt,arc=0pt,
  left=6pt,right=6pt,top=6pt,bottom=6pt,boxsep=0pt]
\setlength{\parskip}{3pt}\setlength{\parindent}{0pt}
{\large\bfseries Abstract}\par
Full-duplex speech models listen while they speak, but building one for a new language has so far required thousands of hours of natively recorded two-channel conversation. We show that speaker-separated web audio can serve as the main training source instead. Our curation pipeline turns Creative Commons-licensed YouTube recordings into 16,503.4 hours of speaker-separated, word-aligned Hindi dialogue in 477,387 clips. On this corpus we train Manushya-7B, a 7.7 billion-parameter Moshi-based model with a 32,000-token Hindi vocabulary, pretrained for one epoch (about 6.7 billion supervised tokens) and finetuned on 150 hours of native two-channel IndicVoices conversation, in about 600 H200 GPU-hours on a single node. In a paired comparison under identical inputs, decoding and streaming harness with Human-1, the public Hindi model trained on about 26,000 hours of native recordings, Manushya-7B lets the user keep the floor in 95.0\% of backchannel tests against 55.0\% (exact McNemar $p = 0.00014$). It also scores higher on pause handling and on judged reply quality in scripted Hindi service calls. We release the model weights, SAIL, a 1,000-hour subset of the training corpus, and the curation pipeline.

\vspace{6pt}
\begin{minipage}[b]{0.7\linewidth}
{\small\color{metagray} Dated: December 2026}\par\vspace{3pt}
{\small\color{metagray} Correspondence: \color{black}\texttt{\textbf{indrayudh.mandal@iitgn.ac.in}}}
\end{minipage}\hfill
\begin{minipage}[b]{0.28\linewidth}\raggedleft
\includegraphics[height=0.85cm]{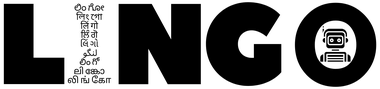}
\end{minipage}
\end{tcolorbox}
\vspace{4pt}

\section{Introduction}

Human conversation is not a sequence of clean turns. The listener signals attention with short backchannels such as \hindi{हाँ}, \hindi{अच्छा} or \hindi{जी}; the speaker pauses mid-sentence without giving up the floor; and the next turn usually begins within a few hundred milliseconds of the previous one~\cite{sacks1974,levinson2015}. A system that talks naturally has to decide, at every moment, whether to stay silent, acknowledge, continue or stop.

Deployed voice assistants are mostly cascades: automatic speech recognition, a text language model, then speech synthesis. A cascade needs an end-of-turn decision before it can reply, discards paralinguistic cues when speech is reduced to text, and adds latency at every stage. Full-duplex spoken dialogue models remove that pipeline. Moshi~\cite{moshi} encodes the user and the system as two parallel token streams and generates its own stream frame by frame while it keeps reading the user stream, so silence, backchannels, overlap and turn changes become ordinary next-token predictions.

Most full-duplex models target English or Chinese (Section~\ref{sec:related}). Moshi has been adapted to Japanese (J-Moshi~\cite{jmoshi}) and to Hindi (Human-1~\cite{human1}). The two adaptations differ in where the two-channel data comes from. J-Moshi pretrains on 69,000 hours of Japanese web audio split into two channels by diarization, then finetunes on 344 hours of natively recorded stereo dialogue. Human-1 trains on about 26,000 hours of natively recorded two-channel Hindi conversation that is not public. In parallel, DuplexChat~\cite{duplexchat} showed that neural speech separation can turn hundreds of thousands of hours of web podcasts into speaker-separated English and Japanese dialogue.

\begin{figure}[t]
\centering
\includegraphics[width=\textwidth]{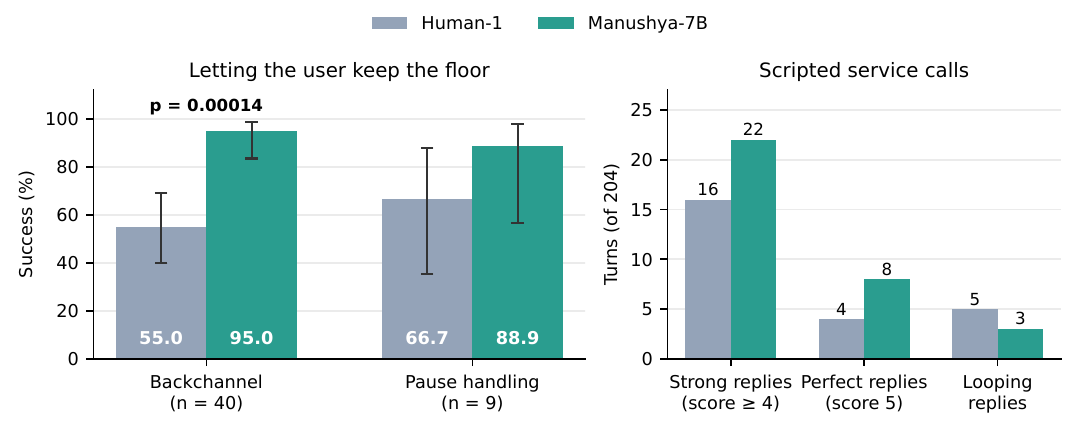}
\caption{Manushya-7B against Human-1 on identical inputs. Left: share of listening tests in which the model lets the user keep the floor, with 95\% Wilson intervals. Right: judged reply quality over 204 turns of scripted Hindi service calls.}
\label{fig:teaser}
\end{figure}

This report brings separation-based web curation to Hindi and shows that a model pretrained on such data lets the user keep the floor far more often than one trained on native recordings. Our contributions are:
\begin{itemize}[leftmargin=1.4em,itemsep=2pt,topsep=3pt]
\item \textbf{Data.} A curation pipeline that finds two-speaker Hindi conversation in Creative Commons-licensed YouTube audio, separates it into one channel per speaker and aligns every word on both channels, yielding 16,503.4 hours of training dialogue (Section~3). We release the pipeline and SAIL, a 1,000-hour subset of the corpus.
\item \textbf{Model.} Manushya-7B, a 7.7 billion-parameter Hindi full-duplex model trained in 75 hours on a single eight-GPU H200 node, about 600 GPU-hours in total (Section~4). We release the weights.
\item \textbf{Evaluation.} A paired comparison with Human-1 under identical inputs, decoding and harness, in which Manushya-7B lets the user keep the floor in 95\% of backchannel tests against 55\% ($p = 0.00014$; Figure~\ref{fig:teaser}, Section~5).
\end{itemize}

\section{Related work}
\label{sec:related}

\paragraph{Full-duplex spoken dialogue models} dGSLM~\cite{dgslm} first modelled two speaker channels jointly with a two-tower Transformer over discrete units, learning realistic turn-taking and overlap with limited semantic content. Moshi~\cite{moshi} combines a 7B text language model with the Mimi codec, models both speakers as parallel streams and predicts a time-aligned text stream as an inner monologue. SyncLLM~\cite{syncllm} synchronises a pretrained language model with a real-time clock by interleaving time-chunked tokens of both speakers. LSLM~\cite{lslm} listens while speaking by fusing a streaming listening channel into a speaking language model. OmniFlatten~\cite{omniflatten} flattens speech and text streams of both parties into one sequence for a GPT-style model and reaches full duplex through staged post-training. Freeze-Omni~\cite{freezeomni} keeps a text language model frozen and adds speech input and output modules, with duplex behaviour driven by chunk-level state prediction. Mini-Omni~\cite{miniomni} generates streaming speech in parallel with text but remains turn-based. Manushya-7B uses the Moshi architecture unchanged.

\paragraph{Adapting full-duplex models to new languages} J-Moshi~\cite{jmoshi} adapts Moshi to Japanese by replacing the text tokenizer, reinitialising the vocabulary-dependent layers, pretraining on the J-CHAT web corpus~\cite{jchat} and finetuning on native stereo dialogue. Its pretraining data is split into two channels by diarization, so overlapping speech is not separated. Human-1~\cite{human1} follows the same adaptation recipe for Hindi on native two-channel recordings. Our recipe follows these two closely; the difference is the source and processing of the pretraining data.

\paragraph{Conversational data from the web} Emilia~\cite{emilia} established a large in-the-wild pipeline (standardisation, source separation, diarization, ASR and filtering) that turns web audio into multilingual training data for speech generation. J-CHAT~\cite{jchat} collects Japanese dialogue from YouTube and podcasts for spoken dialogue modelling. DialogueSidon~\cite{dialoguesidon} jointly restores and separates degraded two-speaker mixtures into speaker-wise tracks, and DuplexChat~\cite{duplexchat} uses it to build a speaker-separated English and Japanese corpus from podcast feeds. Our pipeline belongs to this line and uses DialogueSidon; it differs in targeting Hindi, in identifying language and dyadic structure from the waveform with an omni-modal model, in restricting the source to Creative Commons recordings, and in producing per-channel word alignments for Moshi's text stream.

\paragraph{Evaluating full-duplex behaviour} Full-Duplex-Bench~\cite{fdb} measures pause handling, backchanneling, turn-taking and user interruption with automatic rules. IndicFDB~\cite{indicfdb} extends these categories to ten languages of India, mining samples with VAD-based rules and judging content through a transcribe-translate-judge pipeline. We follow IndicFDB's mining and scoring rules for two of the four categories (Section~\ref{sec:protocol}).

\section{From web audio to duplex training data}

\begin{figure}[t]
\centering
\includegraphics[width=0.92\textwidth]{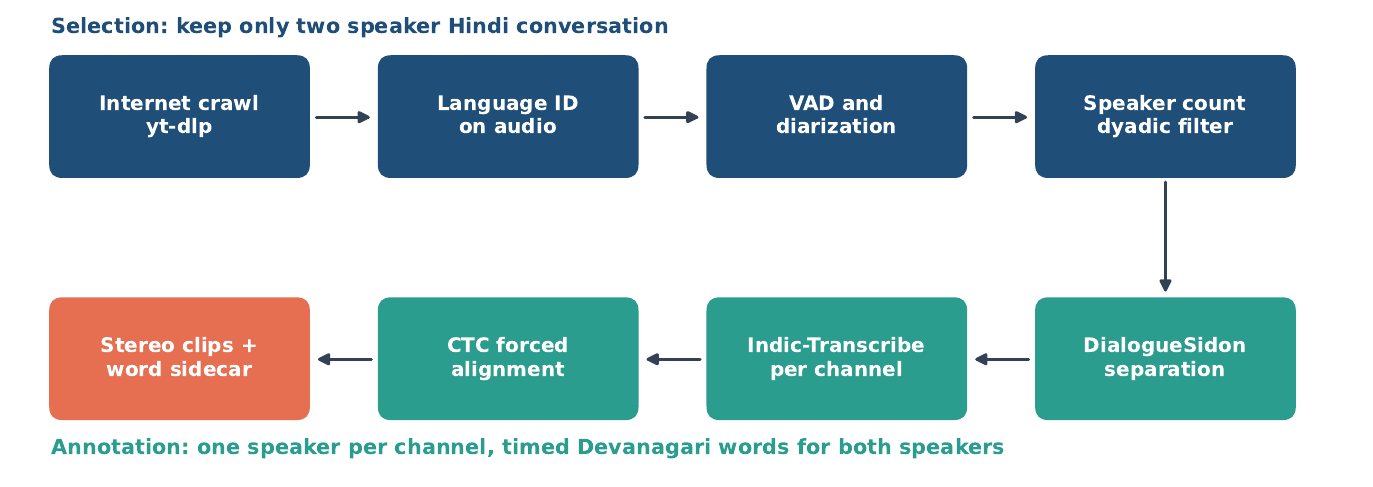}
\caption{The curation pipeline. The selection phase (top) keeps only two-speaker Hindi conversation; the annotation phase (bottom) produces one speaker per channel and timed words for both speakers.}
\label{fig:pipeline}
\end{figure}

Every training example must place each speaker on a separate channel and attach a timed transcript to both (Figure~\ref{fig:pipeline}). The pipeline has a \emph{selection} phase, which decides which recordings are two-person conversations, and an \emph{annotation} phase, which writes the multi-stream format the trainer expects. Titles, tags and descriptions are stored for bookkeeping and never used as labels; every decision is made from the waveform.

\subsection{Selection}

Candidate interviews, discussions and podcasts published under a Creative Commons licence on YouTube are downloaded with yt-dlp~\cite{ytdlp}; only the audio track is kept. The spoken language, the number of distinct voices and whether the voices are in conversation are judged by Nemotron 3 Nano Omni~\cite{nemotron,nemotroncard} on five 45-second windows cut from the middle 80\% of the recording, away from introductions and music. The windows vote, and a file is kept only when at least 60\% of them, and at least two, agree that the language is Hindi. Silero VAD~\cite{silero} marks speech, and the speech ratio drops recordings that are mostly music or silence. pyannote diarization~\cite{pyannote} then estimates the speaker count, each speaker's share of speech, the turn rate and the amount of overlap. The dyadic filter keeps a recording only when diarization and the audio model agree on exactly two active speakers, both speakers hold a meaningful share of the speech, and the floor changes hands regularly. Monologues, lectures, panels and brief second voices are removed.

\subsection{Annotation}

DialogueSidon~\cite{dialoguesidon} splits each mixture into two 24\,kHz, 16-bit streams, one speaker per channel. Overlap remains as simultaneous energy on both channels, which is the signal the model needs to learn backchannels and interruptions. Each channel is transcribed independently with Indic-Transcribe~\cite{indictranscribe} into Devanagari, so each transcript belongs to one speaker and the recogniser sees the other speaker removed. A CTC forced aligner~\cite{ctc} built on IndicWav2Vec~\cite{indicwav2vec} then places every word in time: the Viterbi path consistent with the known transcript recovers character and word boundaries, and both channels of a long session share one timeline. If alignment fails on a clip, its word times fall back to Whisper timestamps or, failing that, to interpolated estimates, which are flagged as approximate.

Each example is a 24\,kHz stereo WAV plus a JSON sidecar of the same name. The left channel is \texttt{SPEAKER\_MAIN} (the model stream in training) and the right channel is \texttt{SPEAKER\_OTHER} (the user stream). Words are stored as \texttt{[word, [start, end], speaker]}, and an index in JSON Lines lists the path and duration of every clip.

\subsection{Corpora}

The pipeline yields 16,503.4 hours in 477,387 clips (Table~\ref{tab:corpus}). Clips have a median duration of 36.8\,s and a mean of 124.5\,s, with a long tail (5th--95th percentile 13.2--358.3\,s). Cutting clips into windows of at most 100\,s produces 875,836 training windows. On a random sample of 23,999 clips, 99.6\% have timed words on both channels, the median speaking rate is 190 words per minute, the median share of words on the first channel is 0.48, and the median clip has 8.8\% of its duration in simultaneous speech. The corpus contains on the order of 162 million timed words. A balance near one half means neither channel is a near-silent track, and the overlap is enough to teach backchannels and interruptions while remaining conversational. A 1,000-hour subset of this corpus is released as SAIL (Section~7).

\begin{table}[t]
\centering
\begin{tabular}{@{}lr@{}}
\toprule
\textbf{Property} & \textbf{Value}\\
\midrule
Total audio & 16,503.4 h\\
Clips / training windows ($\le$ 100 s) & 477,387 / 875,836\\
Median / mean clip duration & 36.8 s / 124.5 s\\
Duration, 5th--95th percentile & 13.2 s -- 358.3 s\\
Format & 24 kHz stereo\\
Clips with words on both channels & 99.6\%\\
Timed words (estimate) & $\sim$162 million\\
Median speaking rate & 190 words/min\\
Median word share on channel 1 & 0.48\\
Median overlapped speech & 8.8\% of the clip\\
\bottomrule
\end{tabular}
\caption{Pretraining corpus. Word-level statistics are measured on 23,999 random clips.}
\label{tab:corpus}
\end{table}

Separation leaves artefacts, so the second stage uses conversations recorded with one speaker per native channel. The source is IndicVoices Hindi~\cite{indicvoices}, filtered rather than used whole: conversation scenarios only (role-play and similar two-party sessions; read speech and monologues dropped); native two-channel sessions only; word-level timestamps, with failed annotations dropped; and a speaker-disjoint held-out split. The result is 149.8 hours (Table~\ref{tab:ft}).

\paragraph{Bandwidth restoration} The IndicVoices recordings are narrowband (8\,kHz), while Mimi expects 24\,kHz input. Each channel is resampled to 16\,kHz and restored with the Sidon v0.1 speech-restoration model~\cite{sidon} (public checkpoint, revision \texttt{b3b02d8}), which outputs 48\,kHz audio that is then resampled to 24\,kHz. The same restored files are used for training, for the held-out split and for the listening-test stimuli of Section~\ref{sec:comparison}, so both evaluated models receive identical audio.

\begin{table}[t]
\centering
\begin{tabular}{@{}lrr@{}}
\toprule
\textbf{Split} & \textbf{Clips} & \textbf{Hours}\\
\midrule
Train & 2,683 & 146.7\\
Held out (speaker-disjoint) & 61 & 3.1\\
\midrule
Total & 2,744 & 149.8\\
\bottomrule
\end{tabular}
\caption{Finetuning corpus: conversation-only IndicVoices Hindi.}
\label{tab:ft}
\end{table}

\section{Model and training}

\subsection{Architecture}

Manushya-7B follows Moshi~\cite{moshi}. The frozen Mimi codec takes 24\,kHz audio and emits one frame every 80\,ms ($f_r = 12.5$\,Hz) with $Q = 8$ residual-vector-quantization codebooks. The first codebook is distilled from WavLM~\cite{wavlm} and carries mostly phonetic content; the rest carry acoustic detail. Together with one text token, each frame has $K = 1 + 2Q = 17$ token streams. A 100\,s training window is 1,250 frames.

A 32-layer causal Temporal Transformer of width 4,096 runs over frames. At each frame the embeddings of all 17 streams from the previous step are summed into one vector, and the output is a context vector over everything both speakers have produced so far. A 6-layer Depth Transformer then runs inside the frame: conditioned on that context, it predicts the text token and then the eight audio codebooks of the model's own speech, one codebook at a time. The expensive model therefore steps once per frame, while codebook dependencies stay inside the small depth model.

The text stream is a time-aligned transcript of the model's own speech. Each word is written on the frame where it starts; frames with no new word are padding. Predicting text before the audio tokens of the same frame acts as an inner monologue, which is why the curation pipeline must emit word times. The user streams are always present in the input, whether the model is speaking or silent, so there is no separate turn-taking module. The language model has about 7.7 billion parameters. Mimi stays frozen in both stages.

\subsection{Hindi adaptation and loss}

The released Moshi text vocabulary does not cover Devanagari. Manushya-7B uses a 32,000-token Hindi SentencePiece model~\cite{sentencepiece}. Three parameter groups are reinitialised at random: the text input embedding of the Temporal Transformer, its text output projection, and the text embedding inside the Depth Transformer. The Transformer blocks, the 16 audio embeddings and the rest of the Depth Transformer are loaded from the released Moshi weights (moshiko, bf16). The model therefore keeps a trained audio pathway and only has to learn the new language and script.

Training is teacher-forced next-token prediction of the text token and the eight model-stream audio tokens; the user stream is input only. The loss is a weighted cross-entropy,
\begin{equation}
\mathcal{L} = \mathcal{L}_{\text{text}} + \mathcal{L}_{\text{audio}}, \qquad
\mathcal{L}_{\text{audio}} = \frac{\alpha\,\ell_1 + \sum_{q=2}^{Q} \ell_q}{\alpha + Q - 1},
\end{equation}
where $\ell_q$ is the cross-entropy of codebook $q$. The semantic first codebook is weighted by $\alpha = 100$. In the text loss, padding tokens are weighted by $\lambda_{\mathrm{pad}} = 0.5$ relative to word tokens, so the model does not spend most of its capacity predicting textual silence.

\subsection{Two stages}

Pretraining is one epoch over the 16,503.4-hour corpus. With 875,836 windows, a per-GPU batch of 16 and 8 data-parallel workers, one epoch is $\lceil 875{,}836/128 \rceil = 6{,}843$ optimiser steps. Each step covers 128 windows: up to 3.6 hours of conversation when every window is full, and about 2.4 hours on average, since the mean window is about 68\,s. The epoch therefore supervises about 6.7 billion tokens of real audio (one text token and eight audio tokens per frame); counting every window at its full 1,250 frames would give 9.85 billion token positions. All parameters are trained. The optimiser is AdamW~\cite{adamw} with $\beta = (0.9, 0.95)$, weight decay 0.1, gradient clipping at 1.0, and a one-cycle learning rate~\cite{onecycle} that warms up over the first 5\% of steps and then anneals from a peak of $3 \times 10^{-5}$.

The training loss falls from 4.76 at step 10 to about 2.07 over the last 500 steps. The early drop is fast because only the text layers start from scratch. Held-out loss, measured every 500 steps on native two-channel Hindi that is not in the pretraining data, falls steadily and is still decreasing at the end of the epoch.

Finetuning starts from step 6,843. Following the split learning-rate recipe of J-Moshi and Human-1~\cite{jmoshi,human1}, the Temporal Transformer uses a peak learning rate of $2 \times 10^{-6}$ and the Depth Transformer $4 \times 10^{-6}$. The global batch is 64 windows (8 per GPU) and training runs for 1,000 steps, which supervises at most 0.72 billion tokens. A checkpoint is saved every 100 steps, and held-out loss is measured every 50 steps on the speaker-disjoint split.

Held-out loss falls from 2.50 at step 50 to a broad minimum between steps 350 and 450 (2.292 to 2.296, perplexity about 4.90), then rises slowly to 2.33 by step 1,000 while the training loss keeps falling: later steps fit the small finetuning set more closely than is useful.

Manushya-7B is the checkpoint at step 400 (held-out loss 2.296, perplexity 4.91), chosen within this minimum after listening and multi-turn checks of the candidate checkpoints. Table~\ref{tab:recipe} lists the recipe.

\begin{table}[t]
\centering
\small
\begin{tabular}{@{}lll@{}}
\toprule
 & \textbf{Pretraining} & \textbf{Finetuning}\\
\midrule
Initialisation & Moshi, text layers reset & Pretraining step 6,843\\
Data & 16,503.4 h web corpus & 150 h IndicVoices subset\\
Window & 100 s & 100 s\\
Per-GPU / global batch & 16 / 128 windows & 8 / 64 windows\\
Optimiser steps & 6,843 (one epoch) & 1,000\\
Peak learning rate & $3 \times 10^{-5}$ & $2 \times 10^{-6}$ temporal, $4 \times 10^{-6}$ depth\\
Schedule & one cycle, 5\% warm-up & one cycle, 5\% warm-up\\
Supervised tokens (real audio) & $\sim$6.7 billion & $\le$0.72 billion\\
Eval / checkpoint interval & 500 / 500 steps & 50 / 100 steps\\
Seed & 42 & 42\\
\bottomrule
\end{tabular}
\caption{Training recipe. Both stages use AdamW, bf16, gradient checkpointing, $\alpha = 100$, $\lambda_{\mathrm{pad}} = 0.5$ and a frozen Mimi codec.}
\label{tab:recipe}
\end{table}

\subsection{Compute and inference}

Both stages ran on one node with eight NVIDIA H200 GPUs (141\,GB HBM3e each), all eight training the model as one data-parallel worker per GPU. PyTorch FSDP~\cite{fsdp} in full-sharding mode splits parameters, gradients and optimiser state across the eight workers and gathers them layer by layer. With bf16 and gradient checkpointing, peak allocated memory is 35.9\,GB per GPU in pretraining and 26.1\,GB in finetuning. A pretraining step took 37.9\,s on average, which corresponds to about 4,750 token positions per second per GPU when every window is counted at full length, or about 3,200 tokens of real audio. The training code is moshi-finetune~\cite{moshifinetune}.

Pretraining took 72.0 hours of wall-clock time, or 576 GPU-hours. Finetuning took a further 3.0 hours, or 24 GPU-hours, including an evaluation pass every 50 steps. From the released English weights to the selected Hindi checkpoint, training used about 600 H200 GPU-hours and 75 hours of wall-clock time (Table~\ref{tab:compute}).

\begin{table}[t]
\centering
\begin{tabular}{@{}lrrr@{}}
\toprule
 & \textbf{Pretraining} & \textbf{Finetuning} & \textbf{Total}\\
\midrule
GPUs & 8 & 8 & \\
Optimiser steps & 6,843 & 1,000 & 7,843\\
Wall-clock time & 72.0 h & 3.0 h & 75.0 h\\
H200 GPU-hours & 576 & 24 & 600\\
Supervised tokens (real audio) & 6.7 B & $\le$0.72 B & $\le$7.4 B\\
Peak memory per GPU & 35.9 GB & 26.1 GB & \\
\bottomrule
\end{tabular}
\caption{Compute for Manushya-7B.}
\label{tab:compute}
\end{table}

At inference the model takes one step per 80\,ms frame: encode the latest user audio with Mimi, run the Temporal Transformer once and the Depth Transformer across the codebooks, and decode the new model frame. On a single GPU the step is faster than real time, so the model can listen and speak continuously. Sampling uses the Moshi defaults: audio temperature 0.8 with top-$k$ 250, and text temperature 0.7 with top-$k$ 25. The checkpoint is 15.3\,GB in bf16. The tokenizer uses byte fallback, so streaming text is decoded with an incremental UTF-8 decoder that joins byte tokens into complete Devanagari characters before display.

\section{Comparison with Human-1}
\label{sec:comparison}

Human-1~\cite{human1} is the public Hindi full-duplex model. We evaluate the released checkpoint \texttt{JoshTalksAI/Human-1} on Hugging Face (\url{https://huggingface.co/JoshTalksAI/Human-1}, revision \texttt{73af99e}). Both systems are Moshi models with 7.7 billion parameters and the same frozen Mimi codec, so the comparison is mainly one of training data and recipe. Human-1 was trained on about 26,000 hours of native two-channel Hindi, with a curated subset of about 990 hours for its second stage. Manushya-7B uses 16,503.4 hours of separated web audio plus 150 hours of IndicVoices, 16,653.4 hours in total, or about 64\% of Human-1's audio. (Our count includes finetuning hours that are separate from pretraining, whereas Human-1's finetuning set is part of its 26,000 hours; our pretraining audio is separated rather than natively recorded.) The evaluated Manushya-7B model is the step-400 checkpoint.

\subsection{Protocol}
\label{sec:protocol}

Both models run on the same H200 in bf16, through the same batched streaming harness, on identical input audio, with the sampling settings above and a fixed seed. Model audio is the left channel and user audio the right. No prompt, system message or decoding change is applied to either model.

\paragraph{Listening tests} Stimuli are mined from the speaker-disjoint held-out split of our IndicVoices finetuning corpus, after the bandwidth restoration of Section~3.3; Manushya-7B was not trained on these conversations. Samples are mined and scored with the IndicFDB and Full-Duplex-Bench rules~\cite{indicfdb,fdb}. Silero VAD finds speech. Inter-pausal units closer than 0.5\,s merge into utterances, and utterances closer than 1.5\,s merge into turns. An utterance shorter than 1.2\,s is a backchannel; an utterance longer than 2\,s is a takeover. \emph{Pause handling} uses a real user turn of 8--40\,s that contains at least one internal pause of 0.5--1.5\,s, with the other speaker silent; success means the model never takes the floor during the turn. The \emph{backchannel} test uses a real monologue turn of 15--45\,s during which the original listener produced only short backchannels; success means the model never takes the floor while the user holds it.

\paragraph{Service calls} Nine scripted Hindi customer dialogues cover six scenarios (gas booking, school-uniform tailoring, travel, a vegetable order, milk delivery and a hotel room, some in two variants). Each script is sampled four times, giving 36 dialogues and 204 model turns per system. Customer lines are synthesised with Gemini 3.8 Flash TTS~\cite{geminitts} (voice \emph{Kore}) at 24\,kHz without restoration; the same customer audio is given to both systems. Each model reply is transcribed with Gemini 3.8 Flash~\cite{gemini38}, and the same model, which is not told which system produced the dialogue, scores every turn and the whole dialogue from 1 to 5. Transcription and judging run at temperature 0 and are identical for both systems; if a TTS or transcription request failed, the call fell back to an earlier Gemini Flash version. A score of 4 or 5 is a \emph{strong} reply; a transcript whose repetition ratio exceeds 0.4 is a \emph{looping} reply.

\paragraph{Statistics} Listening tests are paired and compared with the two-sided exact McNemar test~\cite{mcnemar}, which uses only the discordant pairs; service-call counts use a two-sided Fisher exact test. Percentages carry 95\% Wilson intervals.

\subsection{Results}

The backchannel test separates the two systems clearly (Table~\ref{tab:headline}, Figure~\ref{fig:teaser}). Manushya-7B lets the user keep the floor on 38 of 40 samples against 22 of 40 for Human-1. Both succeed on 21 samples; Manushya-7B alone succeeds on 17 and Human-1 alone on 1, so the exact McNemar test on the 18 discordant pairs gives $p = 0.00014$. In the 17 samples that only Manushya-7B passes, Human-1 talks over the user for between 2.5 and 15.7\,s, while Manushya-7B speaks for at most 1.9\,s and is silent in nine of them. The other five measures also favour Manushya-7B.

On pause handling, Manushya-7B waits through the pause in 8 of 9 samples against 6 of 9 (both succeed on 5, Manushya-7B alone on 3 and Human-1 alone on 1; exact McNemar $p = 0.63$). In each of the three samples that only Manushya-7B passes, Human-1 takes the floor in the middle of the user's turn.

\begin{table}[t]
\centering
\footnotesize
\setlength{\tabcolsep}{4pt}
\begin{tabular}{@{}lcccc@{}}
\toprule
\textbf{Metric} & \textbf{Human-1} & \textbf{Manushya-7B} & $\boldsymbol{n}$ & $\boldsymbol{p}$\\
\midrule
Backchannel success (\%) $\uparrow$ & 55.0 [39.8, 69.3] & 95.0 [83.5, 98.6] & 40 & 0.00014\\
Pause-handling success (\%) $\uparrow$ & 66.7 [35.4, 87.9] & 88.9 [56.5, 98.0] & 9 & 0.63\\
Service-call turn score (1--5) $\uparrow$ & 1.72 & 1.74 & 204 turns & --\\
Service-call dialogue score (1--5) $\uparrow$ & 1.42 & 1.50 & 36 dial. & --\\
Strong replies, score $\ge 4$ (\%) $\uparrow$ & 7.8 [4.9, 12.4] & 10.8 [7.2, 15.8] & 204 turns & 0.39\\
Looping replies (\%) $\downarrow$ & 2.5 [1.1, 5.6] & 1.5 [0.5, 4.2] & 204 turns & 0.72\\
\bottomrule
\end{tabular}
\caption{Headline comparison under identical inputs, decoding and harness, single seed. Brackets: 95\% Wilson intervals. $p$: two-sided exact McNemar test for the paired listening tests, two-sided Fisher exact test for turn counts (turns treated as independent). Mean judge scores are reported without a test.}
\label{tab:headline}
\end{table}

In the scripted service calls, Manushya-7B produces 22 strong replies against 16 ($p = 0.39$), twice as many perfect replies (8 against 4; $p = 0.38$) and fewer repetitive loops (3 against 5; $p = 0.72$). Mean turn and dialogue scores are 1.74 against 1.72 and 1.50 against 1.42.

Judge comments describe a recurring Human-1 failure mode: the model leaves the shopkeeper or receptionist role and drifts into an interviewer persona, announcing an unrelated topic or asking whether its voice can be heard. Manushya-7B more often stays in role and answers briefly, for example quoting a milk price or confirming that food is available. Table~\ref{tab:call} shows one milk-delivery call, with the transcripts in their original Devanagari, scored 3/5 for Manushya-7B and 1/5 for Human-1 on the same customer audio.

\begin{table}[t]
\centering
\small
\begin{tabular}{@{}>{\raggedright}p{3.5cm}>{\raggedright}p{4.3cm}>{\raggedright\arraybackslash}p{6.9cm}@{}}
\toprule
\textbf{Customer} & \textbf{Manushya-7B} & \textbf{Human-1}\\
\midrule
\hindi{हलो, क्या आप दूध वाले भैया बोल रहे हैं?} & \hindi{जी} [5] & \hindi{हेलो? जी जी हम बिल्कुल बिल्कुल। जी मैम, हमारा टॉपिक है कॉलेज का पहला दिन। तो मैम मेरा} [2]\\[3pt]
\hindi{मुझे कल से रोज़ दो लीटर दूध चाहिए।} & \hindi{हो कितने का चाहिए सर?} [3] & \hindi{जी जी जी बिल्कुल बिल्कुल मैम बिल्कुल मैम तो इसके बारे में आप कुछ बताना चाहेंगी?} [2]\\[3pt]
\hindi{दूध कितने रुपये लीटर है?} & \hindi{ये तो चालीस रुपए किलो का कच्चा है} [5] & \hindi{मैम मैं तभी आपको बता दूं तो दूध 10-20 व्यक्तियों में दूध का 10 से 12 लीटर हो जाता था जब मैं कॉलेज} [2]\\[3pt]
\hindi{सुबह कितने बजे दे जाओगे?} & \hindi{तो वो आ तो} [2] & \hindi{नहीं, तुम्हें तुम्हें कुछ पूछना भी नहीं था? कुछ तो बताओ। आप ही कुछ बता दो ना ये कॉलेज में पहला दिन था।} [1]\\[3pt]
\hindi{ठीक है भैया, धन्यवाद।} & \hindi{दस रुपए के लीटर कटता है दस रुपए के लीटर कटता है तो} [2] & \hindi{हेलो। हेलो मैम। धन्यवाद मैम, आप उसके बारे में कुछ बताना चाहेंगी? नहीं तो सर शेयर करेंगे नहीं तो फिर मैं कुछ शेयर करूंगी इसके बारे में सर।} [1]\\
\bottomrule
\end{tabular}
\caption{Milk delivery, sample 1, as transcribed in Devanagari. Bracketed numbers are judge turn scores. Dialogue scores: Manushya-7B 3, Human-1 1.}
\label{tab:call}
\end{table}

\paragraph{Why Manushya-7B listens better} Both training stages repeatedly show one speaker listening while the other talks. The dyadic filter keeps only genuine two-person conversation, with roughly balanced speech and about 9\% natural overlap, and in the finetuning conversations listeners mostly answer with short acknowledgements. We attribute the model's patience as a listener to this curation for dyadic structure rather than to raw data volume.

\section{Scope and next steps}

Our listening tests measure whether a model lets the user keep the floor. The next step is to add the Full-Duplex-Bench turn-taking and user-interruption categories, where responding promptly at the end of a turn and yielding quickly when interrupted are the main targets for Manushya-7B. Larger test sets, several sampling seeds and a human check of the judge will sharpen the comparison further. The held-out pretraining loss was still falling after one epoch, so more Hindi conversation should help directly, and synthetic multi-stream dialogues, as used for Moshi, are the natural route to task knowledge. Nothing in the pipeline is specific to Hindi except the language-identification target, the recogniser and the tokenizer, so the recipe extends to other Indian languages with conversational audio on the web.

\section{Ethics, licensing and release}

\paragraph{Source audio and platform terms} The pretraining audio is restricted to YouTube recordings published under YouTube's Creative Commons licence (CC BY), which allows reuse with attribution. The licence is granted by the uploader, and we cannot verify that every uploader held the rights to all content in a recording. Automated downloading may also be restricted by the platform's terms of service independently of the licence of a video. SAIL is drawn only from this Creative Commons pool, and its users are asked to attribute both SAIL and the original uploaders. The finetuning and evaluation audio comes from IndicVoices~\cite{indicvoices}, which AI4Bharat collected from recruited participants and released under CC BY 4.0.

\paragraph{Consent and privacy} The speakers in the web recordings did not individually consent to the training of speech models; we rely on the uploaders' licences. The recordings are public, but they may contain names or other personal information mentioned in conversation. Requests to remove a recording from SAIL or from the training corpus can be sent to the correspondence address on the first page.

\paragraph{Intended use and misuse} Manushya-7B is intended for research on full-duplex spoken dialogue in Hindi. It speaks in voices learned from its training data, and a full-duplex speech model can be misused for impersonation or for automated calls that deceive the listener. It must not be used to imitate real people, to clone voices, or to deploy an AI caller without disclosing it.

\paragraph{Release} We release three artefacts.
\begin{itemize}[leftmargin=1.4em,itemsep=2pt,topsep=3pt]
\item \textbf{Manushya-7B}, the model weights in bf16 with the Hindi tokenizer and the Mimi codec, under CC BY 4.0: \url{https://huggingface.co/LingoIITGN/Manushya-7B}.
\item \textbf{SAIL} (Stereo Audio in Indic Languages), a 1,000-hour subset of the pretraining corpus: 8,184 Hindi conversation sessions as 24\,kHz, 16-bit stereo audio with one speaker per channel, transcripts for both speakers and word-level alignments, under CC BY 4.0: \url{https://huggingface.co/datasets/LingoIITGN/SAIL}.
\item The \textbf{curation pipeline} code (Indic-Duplex-Crawler), under the MIT licence: \url{https://github.com/lingo-iitgn/Indic-Duplex-Crawler}.
\end{itemize}
The weights derive from the Moshi weights (CC BY 4.0) and were finetuned on IndicVoices (CC BY 4.0); the model card credits all upstream components as their licences require.

\section*{Acknowledgements}

The NVIDIA H200 node used to train and evaluate Manushya-7B was provided by the Lingo Research Group at IIT Gandhinagar, led by Prof.\ Mayank Singh.

\begingroup
\small
\setlength{\parskip}{1pt}

\endgroup

\end{document}